%% file: main.tex
\documentclass[10pt,twocolumn,letterpaper]{article}
\PassOptionsToPackage{dvipsnames}{xcolor}
\usepackage[pagenumbers]{cvpr}
\input{preamble}

\makeatletter
\patchcmd{\@maketitle}{\vskip .375in}{\vskip .08in}{}{}
\patchcmd{\@maketitle}{\vspace*{24pt}}{\vspace*{8pt}}{}{}
\patchcmd{\@maketitle}{\vspace*{12pt}}{\vspace*{0pt}}{}{}
\makeatother
\definecolor{linkblue}{RGB}{32,87,132}
\usepackage[breaklinks,colorlinks,allcolors=linkblue]{hyperref}
\hypersetup{
  pdftitle={GeoSkill: Benchmarking and Evolving Domain Skills for Remote-Sensing Multimodal Agents},
  pdfauthor={Fengxiang Wang, Yueying Li, Mingshuo Chen, Qiuyang Yu, Haoxiang Xia, Boya Miao, Yajie Yang, Hao Chen, Haiyan Zhao, Wenjing Yang, Long Lan},
  pdfsubject={Remote sensing and multimodal agents}
}
\title{GeoSkill: Benchmarking and Evolving Domain Skills\protect\\for Remote-Sensing Multimodal Agents}
\newcommand{\authorname}[2]{\textbf{#1}\ifstrempty{#2}{}{\textsuperscript{#2}}}
\author{%
  \authorname{Fengxiang Wang}{1}\quad
  \authorname{Yueying Li}{1}\quad
  \authorname{Mingshuo Chen}{1}\quad
  \authorname{Qiuyang Yu}{1}\quad
  \authorname{Haoxiang Xia}{2}\\[2pt]
  \authorname{Boya Miao}{1}\quad
  \authorname{Yajie Yang}{3}\quad
  \authorname{Hao Chen}{4}\quad
  \authorname{Haiyan Zhao}{5}\quad
  \authorname{Wenjing Yang}{1}\quad
  \authorname{Long Lan}{1,\textasteriskcentered}\\[6pt]
  {\normalsize\textsuperscript{1}\,National University of Defense Technology, China}\\[-2pt]
  {\normalsize\textsuperscript{2}\,Beihang University, China}\\[-2pt]
  {\normalsize\textsuperscript{3}\,University of the Chinese Academy of Sciences, China}\\[-2pt]
  {\normalsize\textsuperscript{4}\,Shanghai Artificial Intelligence Laboratory, China}\\[-2pt]
  {\normalsize\textsuperscript{5}\,Tsinghua University, Beijing, China}\\[-2.5pt]
  {\small\textsuperscript{\textasteriskcentered}\,Corresponding author: Long Lan (\href{mailto:long.lan@nudt.edu.cn}{\texttt{long.lan@nudt.edu.cn}})}%
}

\begin{document}
\maketitle

\begin{abstract}
Ultra-high-resolution (UHR) remote-sensing interpretation requires coordinating local visual inspection and broader spatial analysis under task-specific constraints. Domain skills encode these procedures as reusable guidance, but whether agents find and carry out such guidance on UHR tasks remains unclear. We introduce GeoSkillBench, with 1,385 questions across 13 UHR tasks, a skill directory mixing 27 expert documents with 87 distractors, reference annotations of each question's relevant procedures, and a shared geospatial tool environment. We compare agents without skills, with autonomous access to the directory, and with self-generated plans. GPT-5.6-Terra reads a full skill document on 91.12\% of questions, whereas the two Qwen models do so on at most 4.91\%, so access does not imply use. Paired trajectories show that guidance does not ensure execution: agents lose spatial scope, leave joint constraints unresolved, and miss temporal correspondence. Skill access raises task-averaged accuracy by only 0.51 to 2.19 points, as corrections are largely offset by regressions on other questions. These failures and regressions motivate GeoSkillAgent, which extracts procedural corrections from failed trajectories and adopts individual and merged library updates only when they improve validation accuracy without lowering held-out stability, keeping model parameters fixed. With GPT-5.6-Terra, it raises task-averaged accuracy from 44.09\% to 46.53\% and improves nine of the 13 tasks.
\end{abstract}

\section{Introduction}
\label{sec:introduction}
Ultra-high-resolution (UHR) remote-sensing imagery covers vast scenes containing numerous small objects and complex spatial layouts~\citep{sun2022fair1m}. Interpreting these scenes requires both fine-grained visual inspection and domain knowledge~\citep{blaschke2014geographic}, as in regional screening and urban change analysis. Recent remote-sensing agents have improved task performance through active image inspection, multi-step reasoning, and geospatial tool use~\citep{liu2025zoomearth,shabbir2026openearthagent}.  However, the procedures that organize these operations often recur across images and queries, and successful tool use does not by itself make those procedures explicitly available for reuse. Agent skills provide a complementary mechanism by packaging procedural knowledge into reusable modules that guide how to approach a class of tasks~\citep{li2026skillsbench,chen2026skillcraft}. For UHR agents, this offers a way to preserve domain expertise across tasks and refine it without modifying the underlying model.

\begin{figure*}[htbp]
\centering
\includegraphics[width=1.0\textwidth]{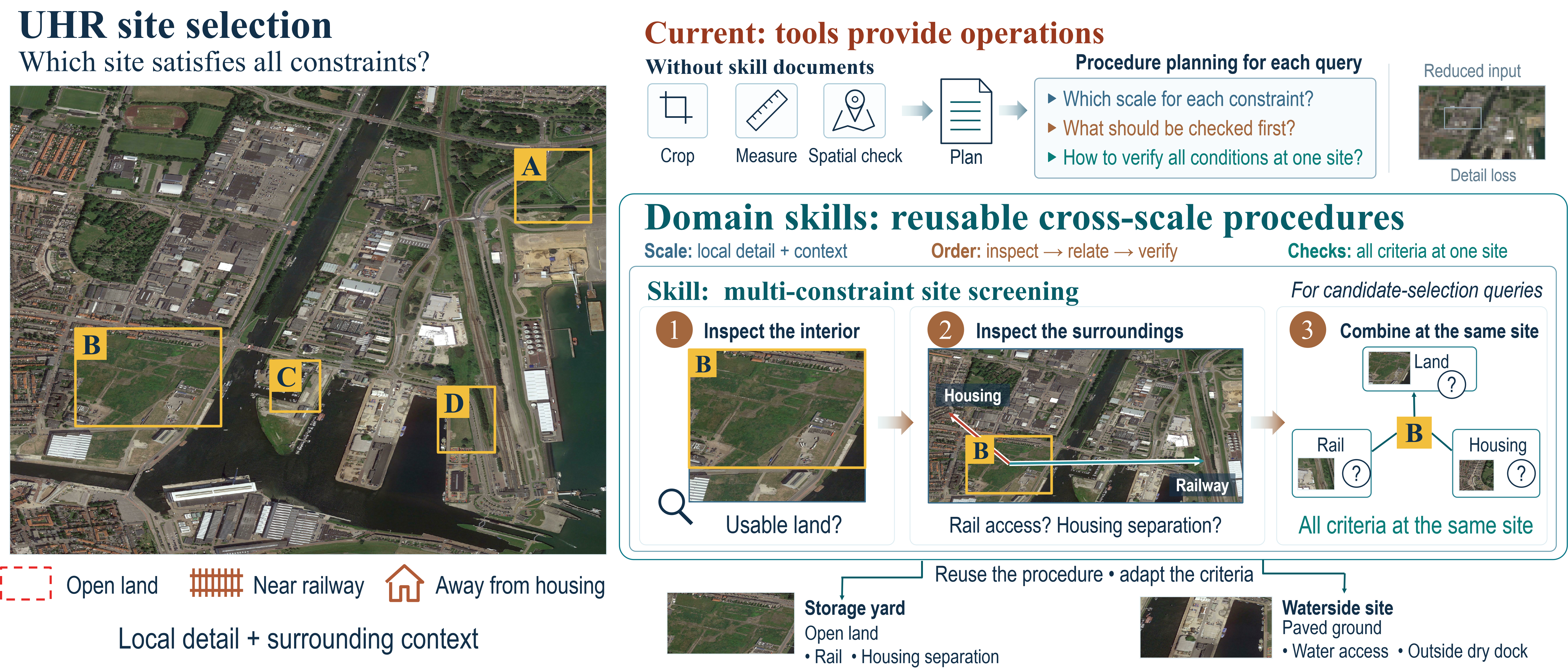}
\caption{\textbf{Domain skills for UHR remote-sensing interpretation.} Tools provide individual operations (top right), whereas domain skills specify observation scales, operation order, and joint checks (bottom right). The bottom examples illustrate reuse of the same procedure under different site-selection criteria.}
\label{fig:intro}
\end{figure*}


Fine-grained recognition in remote-sensing imagery can depend on broader spatial context~\citep{li2023large}. Domain skills provide reusable guidance for UHR interpretation by coordinating local inspection and broader spatial analysis to jointly evaluate task constraints. In Figure~\ref{fig:intro}, selecting an equipment storage yard requires ample undeveloped land, railway proximity, and separation from dense housing. Recognizing these features separately is insufficient: all conditions must hold at the same site, following the multi-criteria logic of GIS-based suitability analysis~\citep{malczewski2004gis}. The waterside-site query changes the criteria but shares the workflow of candidate localization, cross-scale inspection, and joint verification. A domain skill can encode this shared workflow, its applicability conditions, and verification rules for reuse across images and task requirements.

Using a domain skill involves both discovering a relevant procedure and carrying out its checks on the image. An agent may overlook a useful document, lose the designated region during successive crops, or accept a tool response that leaves one of the task's constraints unresolved. Recent studies examine skill utility, composition, and multimodal adaptation~\citep{li2026skillsbench,chen2026skillcraft,jiang2026xskill}. For UHR remote sensing, we ask how agents access procedural guidance, which task outcomes change when it is available, and which execution failures persist.

We introduce \textbf{GeoSkillBench} to study these questions through 1,385 evaluation questions across 13 UHR remote-sensing tasks, reference skill annotations, a structured skill library, and a shared geospatial tool environment. Within each execution model, we compare No Skills (NS), Expert Skill Discovery (WS), and Self-generated Plan (SG). WS gives the agent a directory from which it chooses documents to read; SG asks it to formulate a procedure for the current question. The conditions share base tools and an interaction budget. Question-level answers, document reads, and tool trajectories connect task performance to autonomous discovery and execution.

The evaluation reveals markedly different discovery behavior. GPT-5.6-Terra reads skill bodies on 91.12\% of questions, compared with 0.14\% for Qwen3.5-9B and 4.91\% for Qwen2.5-VL-72B. WS has higher task-averaged accuracy than NS for all three models, but task-level changes vary by model. Access also leaves execution challenges unresolved: paired cases expose lost spatial scope, incomplete checks of site constraints, and missing correspondence between objects across time points. Finally, improvements and regressions largely offset one another. This motivates refining the procedures exposed by failed trajectories while evaluating how each update affects the broader question set.

To study skill-library refinement within this setting, we introduce GeoSkillAgent and a dedicated training set.
Starting from an expert-curated SkillBank, GeoSkillAgent extracts procedural corrections from failed trajectories and consolidates them into skill revisions or additions. Candidate updates are checked for validation gains and non-decreasing overall accuracy on a separate stability subset. The merged bank is checked again because updates can interact when used together. Model parameters remain fixed. With GPT-5.6-Terra, the final-bank evaluation reaches 46.53\% task-averaged accuracy, compared with 44.09\% for static-library WS. Nine of the 13 tasks improve, three remain unchanged, and one declines.

Our contributions are as follows:
\begin{itemize}[leftmargin=1.5em,itemsep=2pt,parsep=0pt,topsep=4pt]
    \item We introduce GeoSkillBench, linking 1,385 evaluation questions across 13 UHR remote-sensing tasks to reference skill annotations, procedural documents, and a shared tool environment for evaluating autonomous skill discovery and use.

    \item We analyze model-dependent skill retrieval, spatial and temporal execution gaps, and the improvements and regressions underlying aggregate performance through paired answers and trajectories.

    \item We provide GeoSkillAgent and a dedicated training set to study library refinement through failure feedback, candidate validation, and merged-bank checks.
\end{itemize}

\section{Related work}
\label{sec:related-work}
\textbf{Remote sensing multimodal benchmarks.}
\label{sec:remote-sensing-multimodal-benchmarks}
Remote-sensing benchmarks cover visual question answering, captioning,    and grounding~\citep{lobry2020rsvqa,hu2023rsgpt,muhtar2024lhrsbot,li2024vrsbench}. GEOBench-VLM~\citep{danish2025geobenchvlm} extends evaluation to temporal and non-optical imagery. OmniEarth~\citep{fu2026omniearth} covers multi-source geospatial tasks, while OmniEarth-Bench~\citep{wang2025omniearthbench} spans broader Earth-science domains. XLRS-Bench, RSHR-Bench, and LRS-VQA focus on interpreting large, high-resolution images~\citep{wang2025xlrsbench,dang2025rshrbench,luo2025coarse}. Earth-Bench~\citep{feng2026earthagent} evaluates geospatial tool use, including execution trajectories, and GeoMMBench~\citep{xiao2026geommbench} targets expert-level multimodal geoscience reasoning. GeoSkillBench complements these resources by linking UHR questions to procedural skill requirements (Table~\ref{tab:benchmark_comparison}).

\textbf{Vision-language models and agents for remote sensing.}
\label{sec:vision-language-agents-for-remote-sensing}
Vision-language agents interleave reasoning with tool execution, building on reasoning-and-acting frameworks such as ReAct~\citep{yao2023react}. Visual Sketchpad and DeepEyes extend this approach to visual manipulation and inspection~\citep{hu2024visualsketchpad,zheng2025deepeyes}. For UHR remote sensing, GeoLLaVA-8K selects informative visual tokens~\citep{wang2025geollava8k}, while ZoomEarth learns to crop and zoom for active inspection~\citep{liu2025zoomearth}. ThinkGeo, Earth-Agent, and GeoMMAgent coordinate geospatial tools for image interpretation and spatial analysis~\citep{shabbir2025thinkgeo,feng2026earthagent,xiao2026geommbench}. OpenEarthAgent uses validated tool trajectories for supervised training~\citep{shabbir2026openearthagent}. OpenEarth-Agent retrieves expert workflow scripts to support dynamic tool creation~\citep{zhao2026openearthagent}.

\begin{table*}[t!]
\centering
\small

\caption{\textbf{Comparison with multimodal and geospatial agent benchmarks.}
Resolution gives source-image dimensions in pixels; RS denotes remote sensing. Size counts questions or agent tasks, including training splits where reported. GeoSkillBench reports its evaluation set. Human, Semi, and Auto denote manual, mixed, and automatic construction. Skill Eval denotes controlled comparisons of skill guidance with the model and base tools fixed. -- denotes unavailable data.}
\label{tab:benchmark_comparison}
\setlength{\tabcolsep}{4pt}
\newcommand{\benchYes}{\textcolor{myforestgreen}{\ding{52}}}
\begin{tabular*}{\textwidth}{@{\extracolsep{\fill}}lccccccc@{}}
\toprule
\smash{\rlap{\color{gray!15}\rule[-\dimexpr\dp\strutbox+\aboverulesep\relax]{\textwidth}{\dimexpr\ht\strutbox+\dp\strutbox+\aboverulesep+\belowrulesep\relax}}}%
\textbf{Benchmark} & \textbf{Resolution} & \textbf{RS} & \textbf{Size} & \textbf{Annot.} & \textbf{Tools} & \textbf{Skills} & \textbf{Skill Eval} \\
\midrule
\multicolumn{8}{l}{\textit{\textcolor{gray}{General Benchmarks}}} \\
MMBench~\citep{liu2024mmbench} & $512\times270$ & \xmark & 3{,}217 & Human & \xmark & \xmark & \xmark \\
MME-RealWorld~\citep{zhang2025mmerealworld} & $\approx2{,}000\times1{,}500$ & \xmark & 29{,}429 & Human & \xmark & \xmark & \xmark \\
\midrule
\multicolumn{8}{l}{\textit{\textcolor{gray}{RS Benchmarks}}} \\
RSVQA-HR~\citep{lobry2020rsvqa} & $512\times512$ & \cmark & 1{,}066{,}316 & Auto & \xmark & \xmark & \xmark \\
VRSBench~\citep{li2024vrsbench} & $512\times512$ & \cmark & 123{,}221 & Semi & \xmark & \xmark & \xmark \\
XLRS-Bench~\citep{wang2025xlrsbench} & $8{,}500\times8{,}500$ & \cmark & 32{,}389 & Human & \xmark & \xmark & \xmark \\
RSHR-Bench~\citep{dang2025rshrbench} & $8{,}700\times8{,}065$ & \cmark & 1{,}932 & Semi & \xmark & \xmark & \xmark \\
LRS-VQA~\citep{luo2025coarse} & 1{,}024--27{,}328 & \cmark & 7{,}333 & Semi & \xmark & \xmark & \xmark \\
\midrule
\multicolumn{8}{l}{\textit{\textcolor{gray}{RS Agent Benchmarks}}} \\
ThinkGeo~\citep{shabbir2025thinkgeo} & -- & \cmark & 486 & Semi & \cmark & \xmark & \xmark \\
OpenEarth-Bench~\citep{zhao2026openearthagent} & -- & \cmark & 596 & Semi & \cmark & \cmark & \xmark \\
GeoLLM-QA~\citep{singh2024geollmqa} & -- & \cmark & 1{,}000 & Semi & \cmark & \xmark & \xmark \\
GeoMMBench~\citep{xiao2026geommbench} & -- & \cmark & 1{,}053 & Human & \cmark & \xmark & \xmark \\
\midrule
\textbf{GeoSkillBench (Ours)} & $\bm{\approx8{,}000\times8{,}000}$ & \benchYes & \textbf{1{,}385} & \textbf{Semi} & \benchYes & \benchYes & \benchYes \\
\bottomrule
\end{tabular*}
\end{table*}

\textbf{Skill-based agent augmentation.}
\label{sec:skill-based-agent-augmentation}
Reusable skills allow agents to accumulate procedures across tasks. Voyager stores executable skills~\citep{wang2023voyager}. ReasoningBank and ACE distill execution feedback into strategy memories and evolving context playbooks~\citep{ouyang2026reasoningbank,zhang2026ace}. SkillsBench evaluates skill utility~\citep{li2026skillsbench}, SkillCraft studies reusable tool compositions~\citep{chen2026skillcraft}, and SkillFlow benchmarks continual skill reuse and refinement~\citep{zhang2026skillflow}. XSkill extracts skills and action-level experience from multimodal trajectories~\citep{jiang2026xskill}. SkillRL couples a skill library with policy training~\citep{xia2026skillrl}. Trace2Skill consolidates recurring trajectory lessons into reusable procedures~\citep{ni2026trace2skill}. EvoSkill analyzes failures, edits or adds skills, and uses held-out validation with a frozen backbone~\citep{alzubi2026evoskill}. GeoSkillBench brings skill discovery and use into UHR remote-sensing evaluation, relating retrieved procedures to spatial inspection, task constraints, and answer changes. GeoSkillAgent uses this setting to study refinement of the expert library through execution feedback.

\section{GeoSkillBench}
\label{sec:geoskillbench}

GeoSkillBench evaluates how multimodal agents access and use procedural knowledge in UHR remote sensing. It links UHR questions to reference skill annotations, reusable procedural documents, and a shared tool environment, enabling within-model comparisons of expert guidance and model-generated plans across different task demands.

\begin{figure*}[!t]
\centering
\captionsetup{skip=5pt}
\begin{minipage}[t]{0.48\textwidth}
\vspace{0pt}
\centering
\includegraphics[height=0.85\linewidth,keepaspectratio]{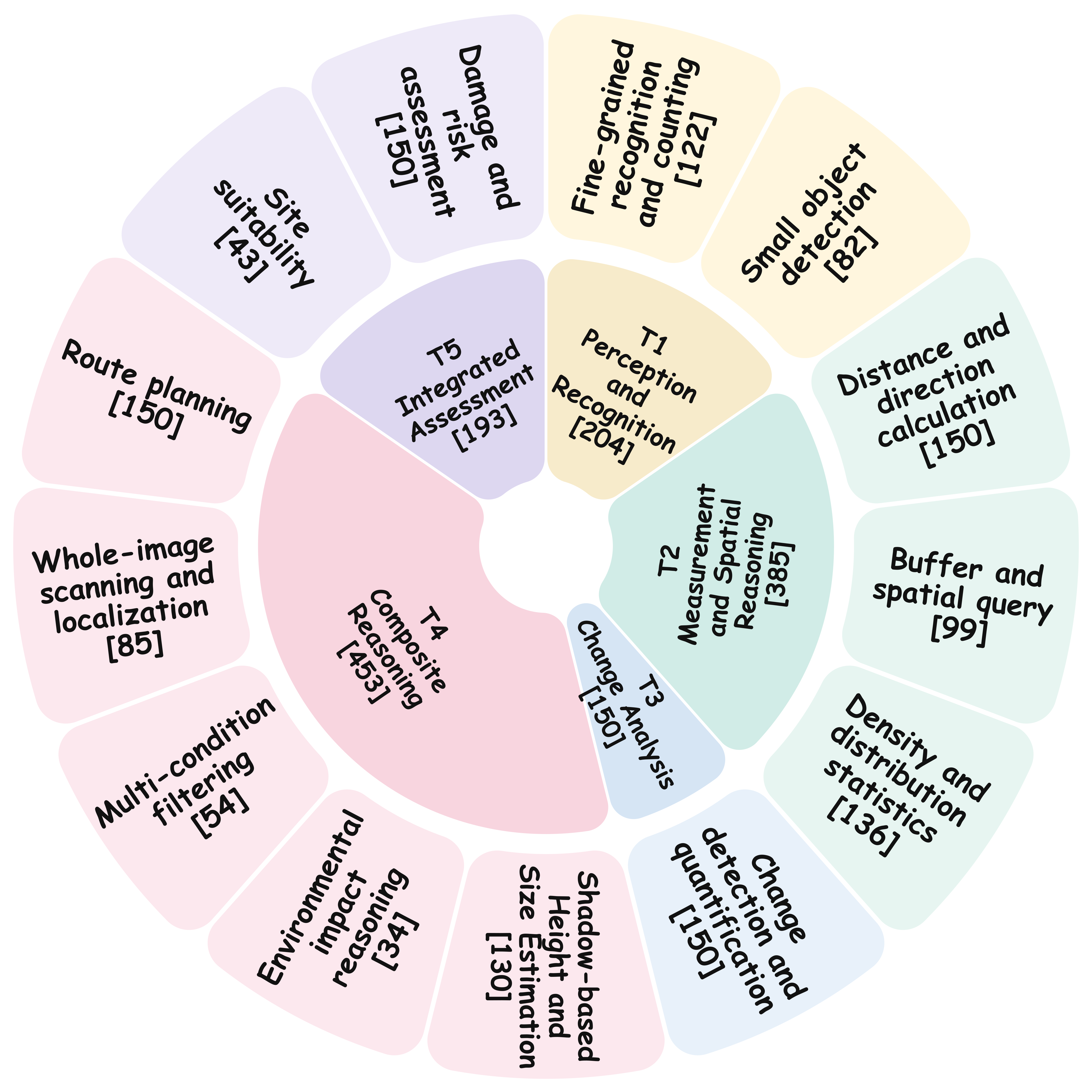}
\caption{\textbf{Task coverage in GeoSkillBench.} Brackets show question counts; task sectors have equal width.}
\label{fig:task}
\end{minipage}\hfill
\begin{minipage}[t]{0.48\textwidth}
\vspace{0pt}
\centering
\includegraphics[height=0.85\linewidth,keepaspectratio]{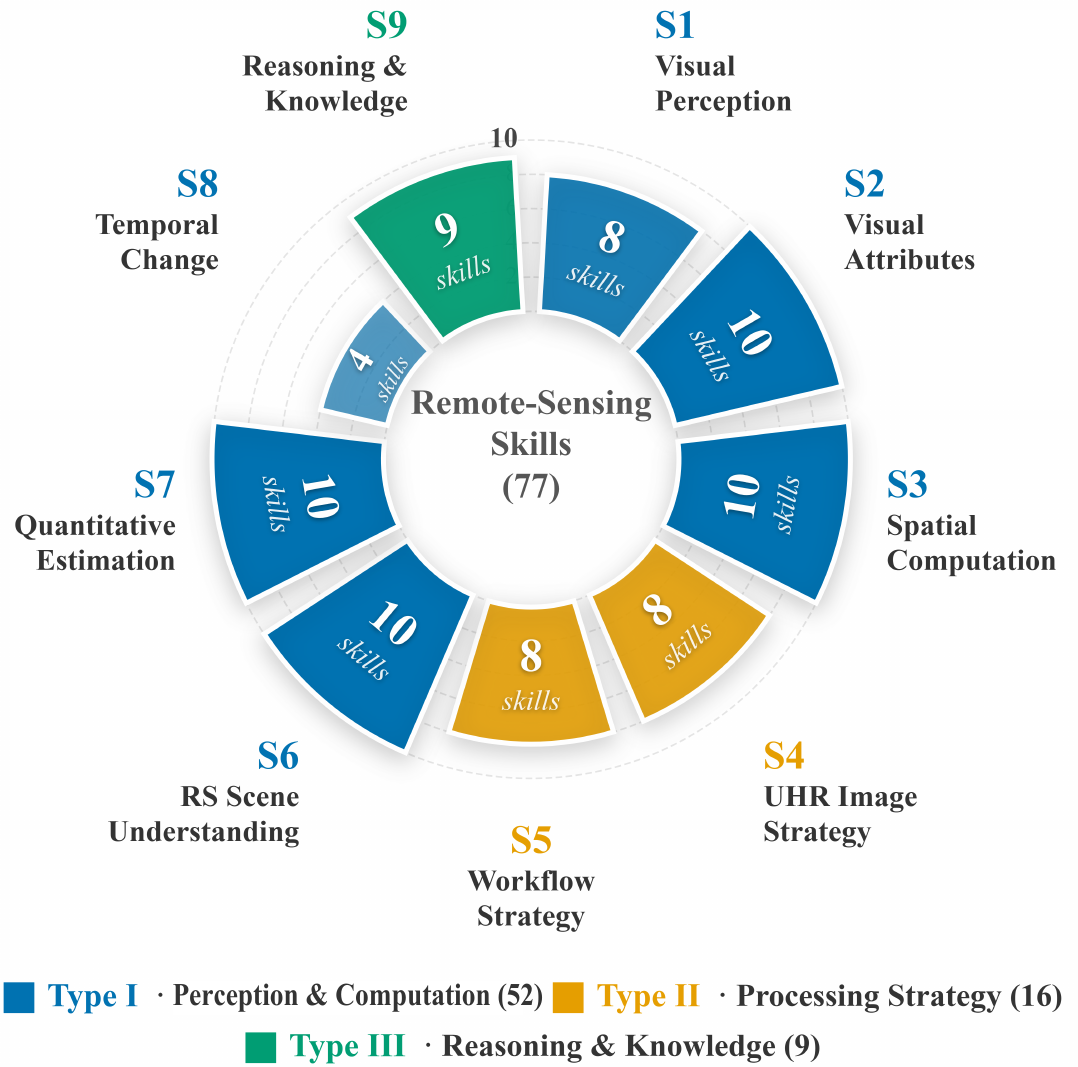}
\caption{\textbf{Taxonomy of 77 atomic remote-sensing skills.}}
\label{fig:skill}
\end{minipage}
\end{figure*}

\label{sec:evaluation-dimensions}
\textbf{Task design and coverage.}
The evaluation set contains 1,385 four-choice questions across 13 task types and 831 source scenes. Five dimensions cover perception and recognition (T1), measurement and spatial reasoning (T2), change analysis (T3), composite reasoning (T4), and integrated assessment (T5), with counts shown in Figure~\ref{fig:task}. T1 forms the perception level, T2--T3 the analysis level, and T4--T5 the reasoning level, with 204, 535, and 646 questions, respectively. The set includes 1,235 single-image questions and 150 change-analysis questions using paired images from two time points. Appendix~A details the task distribution and cognitive levels.

\begin{figure*}[!t]
\centering
\includegraphics[width=0.90\textwidth]{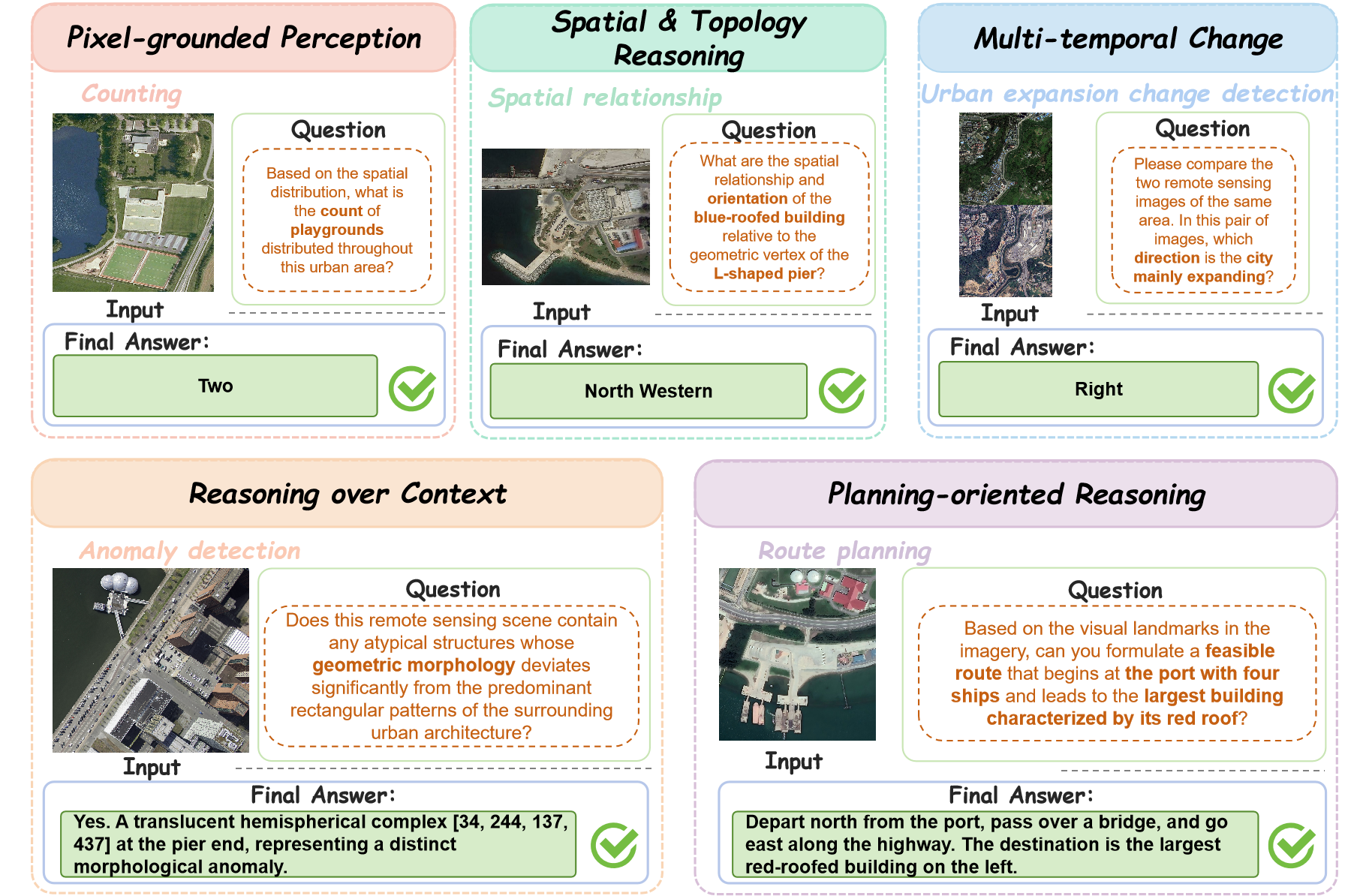}
\caption{\textbf{Illustrative remote-sensing questions spanning perception, spatial analysis, change analysis, and reasoning.}}
\label{fig:task_overview}
\end{figure*}

\begin{samepage}
The task design connects visual observations with the procedures needed to interpret them. Figure~\ref{fig:task_overview} provides illustrative remote-sensing questions. Regional screening combines locating the specified area, inspecting candidate sites, and applying the spatial and visual criteria to the same site. These demands make image navigation, local inspection, and skill composition central to the evaluation.\par
\end{samepage}

\label{sec:data-construction-and-statistics}
\textbf{Dataset construction and quality control.}
We draw UHR remote-sensing imagery and source questions from XLRS-Bench and OmniEarth-Bench \citep{wang2025xlrsbench,wang2025omniearthbench}. Questions are constructed through source reuse, answer-preserving rephrasing, and visual generation. The first two routes retain reference answers from the source benchmarks. For visual generation, a vision-language model selects a region within an image tile and generates a question, options, and an answer. The question is then mapped to the source image, with regions specified in source-image pixel coordinates. Each record retains its source and spatial provenance.
We construct a pool of 9,250 candidate questions and apply structural quality control. Structural checks cover answer formats, annotation references, and cross-field consistency, and remove duplicate options and references to absent visual markers. Per-task quotas and limits on repeated source scenes and option sets balance the evaluation set, which contains 923 questions with source-benchmark answers and 462 visually generated questions. A team of 10 experts reviewed all questions, reference answers, and skill annotations, as well as the skill library described below. A separate training split of 1,697 questions supports skill refinement and shares no source scenes with the evaluation set.
Appendix~A provides the complete task statistics, construction rules, and data-split details.

\label{sec:skill-library}
\textbf{Skill annotation and library.}
An atomic skill is the smallest unit used in our task annotations. We define 77 atomic skills spanning perception and computation, processing and workflow strategies, and reasoning and domain knowledge (Figure~\ref{fig:skill}). Nine skill dimensions (S1--S9) classify these operations; the task dimensions (T1--T5) classify the questions. Task specifications assign each question $i$ a reference set $\mathcal A_i$ of atomic skills. With $m(s)$ mapping atomic skill $s$ to its document in a 27-document library, the reference document set and annotated skill count are
\begin{equation}
\label{eq:benchmark-skill-mapping}
\mathcal R_i=\{m(s):s\in\mathcal A_i\},\qquad n_i=|\mathcal A_i|.
\end{equation}
Evaluation questions are annotated with 4--7 skills each (mean 5.29), covering 31 of the 77 skills across all nine dimensions. Multiple skills can share a document that combines them into a workflow, such as temporal comparison or consistency checking.
Each skill document specifies when it applies and provides a procedural workflow. The workflow connects visual observations, intermediate computations, and decision criteria. Some documents also include parameter guidance, consistency checks, and reference materials. The sets $\mathcal R_i$ remain hidden from the agent and are used to analyze which relevant documents it reads.
Appendix~B gives the full taxonomy, document mapping, and annotation examples.

\label{sec:evaluation-environment-and-protocol}
\textbf{Evaluation environment and protocol.}
The environment registers 38 tools covering perception, image manipulation, spatial computation, logic, statistics, aggregation, validation, and supporting operations. The agent receives an overview of the input image, with request images limited to a 2,048-pixel long side. Regional tools access the original pixels to provide local views for detailed inspection. Perceptual tools use the evaluated model, while coordinate calculations use deterministic operations. External retrieval is disabled in the evaluation configuration.
We compare three conditions on the same questions. They share the model, base tools, image preprocessing, and a 12-round interaction budget that includes the final answer. When needed, the last round requests only the answer. \textbf{No Skills (NS)} provides tool access without skill documents. \textbf{Expert Skill Discovery (WS)} provides a directory of 27 domain documents and 87 general-domain distractor documents. The agent selects documents from their directory descriptions and reads procedures and references through dedicated tools. Mixing in distractors makes reading the relevant documents a measurable choice rather than a default. \textbf{Self-generated Plan (SG)} asks the model to produce a procedural plan for the current question in its first round and then execute it. WS and SG compare autonomous expert-skill discovery with self-generated planning under a shared interaction budget. Skill reads and the planning action consume the shared interaction budget.
We report task-averaged exact-match accuracy $A$ and three paired contrasts:
\begin{equation}
\label{eq:benchmark-guidance-effects}
\begin{aligned}
\Delta_{\mathrm{expert}} &= A_{\mathrm{WS}}-A_{\mathrm{NS}},\qquad
\Delta_{\mathrm{plan}} = A_{\mathrm{SG}}-A_{\mathrm{NS}},\\
\Delta_{\mathrm{gap}} &= A_{\mathrm{WS}}-A_{\mathrm{SG}}.
\end{aligned}
\end{equation}
$\Delta_{\mathrm{expert}}$ and $\Delta_{\mathrm{plan}}$ measure the effects of expert skill access and generated plans, and $\Delta_{\mathrm{gap}}$ compares the two forms of guidance.

Appendix~C details the prompts, tools, execution settings, and scoring procedures.

\begin{figure*}[tbp]
\centering
\includegraphics[width=\textwidth]{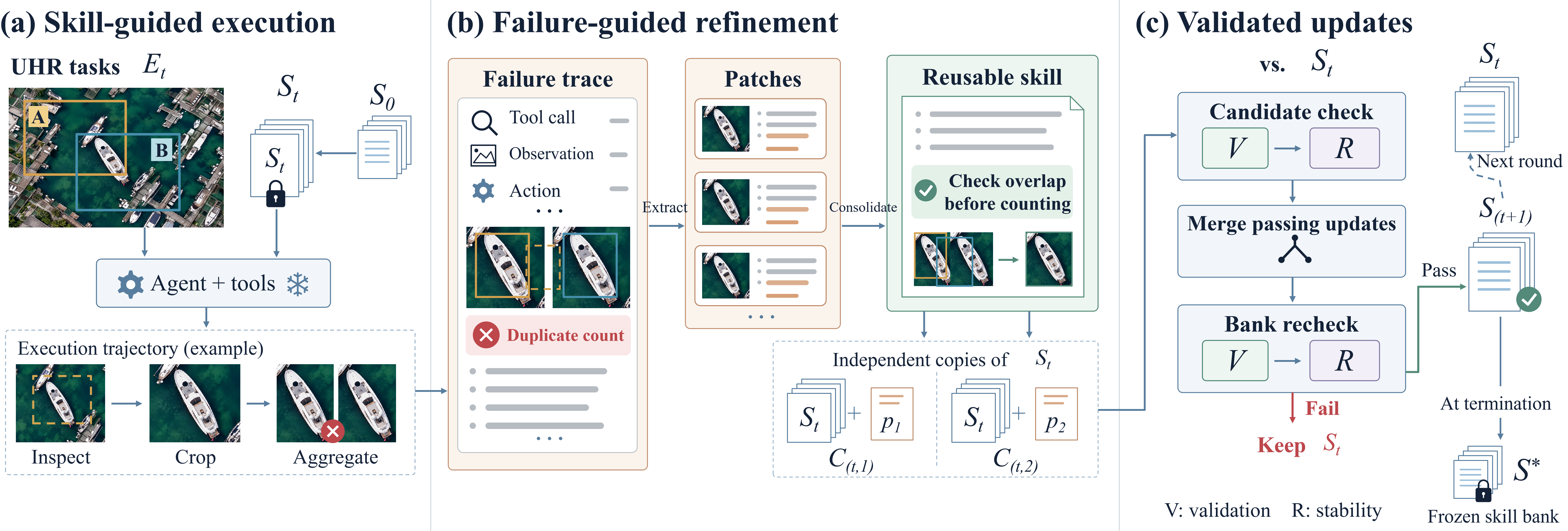}
\caption{\textbf{Overview of GeoSkillAgent.} (a) The agent executes evolution tasks with the frozen SkillBank. (b) Failed trajectories yield reusable procedural patches, illustrated by an overlap check for regional counting. (c) Candidate banks are evaluated independently against the current bank. Passing updates are merged and rechecked for validation gains and stability before adoption. The final bank is frozen for testing.}
\label{fig:method}
\end{figure*}

\section{GeoSkillAgent}
\label{sec:geoskillagent}

\label{sec:geoskillagent-overview}
UHR remote-sensing tasks require agents to inspect local regions, preserve spatial context across scales, and combine observations under task-specific constraints. The many combinations of scene layouts, observation regions, and constraints expose long-tail failure modes that are difficult to anticipate in an expert skill library. The benchmark analysis in Section~\ref{sec:experiments} points to two properties of these failures. First, the execution gaps are procedural: agents lose the region of interest across crops, leave a constraint unchecked, or crop the two dates of a temporal pair inconsistently. Such gaps can be repaired in skill text, for example by requiring an overlap check before aggregation or the same box for both dates, so GeoSkillAgent derives revisions from failed trajectories under the current library. Second, net gains conceal many regressions, so a revision that fixes its originating cases can break others. Each candidate is therefore checked on held-out validation and stability subsets, and the merged bank is checked again. Because refinement edits only the library, it requires no access to model weights and applies to models available only through an API.

Starting from an expert-authored SkillBank $S_0$, GeoSkillAgent alternates between skill-guided execution, failure-guided patch extraction, and validated skill updates (Figure~\ref{fig:method}). At round $t$, the currently accepted bank $S_t$ is frozen as the execution library and the reference for evaluating updates. A dedicated training split provides evolution questions $E_t$ and fixed validation and stability subsets $V$ and $R$. These subsets are separated by scene and are disjoint from the final test set. Model parameters remain fixed throughout the process.

\label{sec:skill-augmented-reasoning}
\textbf{Skill-Augmented Execution.}
On $E_t$, the agent accesses the directory of the frozen bank $S_t$ and reads procedures as needed to guide local inspection, spatial computation, and result checking (Figure~\ref{fig:method}(a)). For image $I_i$ and question $q_i$, execution yields a trajectory and an answer:
\begin{equation}
\label{eq:geoskillagent-rollout}
\begin{aligned}
(\tau_i,\hat y_i)&=\operatorname{Rollout}_{\theta}(I_i,q_i;S_t),\qquad i\in E_t,\\
\tau_i&=\bigl[(r_{i,j},a_{i,j},o_{i,j})\bigr]_{j=1}^{T_i},
\end{aligned}
\end{equation}
where $\theta$ denotes the fixed model parameters and each step records the reasoning text $r_{i,j}$, tool call and arguments $a_{i,j}$, and observation $o_{i,j}$. Skill reads are retained to link retrieved guidance to execution.

\label{sec:failure-guided-skill-deepening}
\textbf{Failure-Guided Patch Extraction.}
Executions fail when the predicted option $\hat y_i$ differs from the reference $y_i$ or is missing or invalid. Let $\mathcal F_t\subseteq E_t$ index failed trajectories with usable records. Patch extraction examines retrieved guidance, tool arguments, operation order, and intermediate observations to propose procedural corrections (Figure~\ref{fig:method}(b)):
\begin{equation}
\label{eq:geoskillagent-patch-extraction}
\mathcal P_t=\bigl\{\operatorname{Extract}(\tau_i,S_t)\mid i\in\mathcal F_t\bigr\}.
\end{equation} Each patch specifies a proposed diagnosis, triggering conditions, target skill section, and correction; source questions and supporting traces are stored separately.

Reusable patches retain general categories and applicability conditions while removing question text, options, answers, coordinates, image paths, and other instance-specific details. For example, a patch can require an overlap check before aggregating regional counts to address duplicate counting across overlapping crops.

\label{sec:skill-consolidation-validation}
\textbf{Skill Consolidation and Validation.}
We group patches by procedural failure and target skill section, deduplicate corrections, and resolve overlaps deterministically. Each update adds a skill with a unique identifier or revises a declared section, specifying applicability conditions, operations, and checks. Applying each update $p_{t,i}$ to an independent copy of $S_t$ produces a candidate bank $C_{t,i}=\operatorname{Apply}(\operatorname{Clone}(S_t),p_{t,i})$.

Candidates and $S_t$ are evaluated on the same $V$ and $R$ under shared execution settings (Figure~\ref{fig:method}(c)). Let $\operatorname{Acc}(C,D)$ be the fraction of correct answers on subset $D$ and $\Delta_D(C;S_t)=\operatorname{Acc}(C,D)-\operatorname{Acc}(S_t,D)$. A candidate passes if it answers at least one additional question correctly on $V$, giving $\delta_V=1/|V|$, and maintains or improves overall accuracy on $R$:
\begin{equation}
\label{eq:geoskillagent-acceptance}
\begin{aligned}
G(C;S_t)=\mathbf{1}\bigl[&\Delta_V(C;S_t)\geq\delta_V\\
&\land\ \Delta_R(C;S_t)\geq 0\bigr].
\end{aligned}
\end{equation}
The passing updates $A_t=\{p_{t,i}:G(C_{t,i};S_t)=1\}$ are merged in a fixed order, and the combined bank is checked against $S_t$ with the same rule:
\begin{equation}
\label{eq:geoskillagent-merge}
\widetilde S_{t+1}=\operatorname{Merge}(S_t,A_t),\quad
S_{t+1}=
\begin{cases}
\widetilde S_{t+1}, & G(\widetilde S_{t+1};S_t)=1,\\
S_t, & \text{otherwise}.
\end{cases}
\end{equation}
This tests interactions among individually useful updates; if no candidate passes, $S_t$ is retained. The final bank $S^\ast$ is frozen for evaluation through the benchmark's skill-discovery interface. Appendix~D gives the full algorithm, execution settings, and update records.

\begin{table*}[t]
\centering
\small
\captionsetup{skip=4pt}
\definecolor{gsFirst}{HTML}{BDDDCB}
\definecolor{gsSecond}{HTML}{E1EDB9}
\definecolor{gsThird}{HTML}{FFF8C2}
\definecolor{gsHeader}{HTML}{EAEAEA}
\caption{\textbf{Accuracy (\%) on all 13 tasks.} NS, WS, and SG denote No Skills, Expert Skill Discovery, and Self-generated Plan. GeoSkillAgent uses GPT-5.6-Terra; GPT-WS is its static-library baseline. \mbox{Row-wise ranks: \colorbox{gsFirst}{\strut\textbf{1st}}, \colorbox{gsSecond}{\strut 2nd}, and \colorbox{gsThird}{\strut 3rd}}. Ties share a rank. Task names appear in Appendix~A.}
\label{tab:main_results}
\setlength{\tabcolsep}{2.0pt}
\renewcommand{\arraystretch}{0.98}
\begin{tabularx}{\linewidth}{@{}l*{9}{>{\raggedleft\arraybackslash}X}c@{}}
\toprule
\rowcolor{gsHeader}
\textbf{Task} & \multicolumn{3}{c}{GPT-5.6-Terra} & \multicolumn{3}{c}{Qwen3.5-9B} & \multicolumn{3}{c}{Qwen2.5-VL-72B} & \makecell{\textbf{GeoSkillAgent}\\\textbf{(Ours)}} \\
\cmidrule(lr){2-4}\cmidrule(lr){5-7}\cmidrule(lr){8-10}\cmidrule(l){11-11}
\rowcolor{gsHeader}
 & NS & WS & SG & NS & WS & SG & NS & WS & SG & $S_1$ \\
\midrule
T1.1 & \cellcolor{gsSecond}37.70 & \cellcolor{gsThird}36.89 & 36.07 & 31.97 & 36.07 & 32.79 & 34.43 & 33.61 & \cellcolor{gsSecond}37.70 & \cellcolor{gsFirst}\textbf{39.34} \\
T1.2 & 46.34 & 48.78 & 43.90 & 53.66 & \cellcolor{gsSecond}56.10 & \cellcolor{gsFirst}\textbf{58.54} & \cellcolor{gsThird}54.88 & 50.00 & 51.22 & 50.00 \\
T2.1 & 28.00 & \cellcolor{gsThird}34.00 & \cellcolor{gsFirst}\textbf{38.00} & 19.33 & 17.33 & 24.00 & 16.67 & 18.67 & 17.33 & \cellcolor{gsSecond}36.67 \\
T2.2 & 53.54 & \cellcolor{gsThird}55.56 & \cellcolor{gsSecond}57.58 & 39.39 & 48.48 & \cellcolor{gsThird}55.56 & 48.48 & 47.47 & 48.48 & \cellcolor{gsFirst}\textbf{58.59} \\
T2.3 & \cellcolor{gsFirst}\textbf{72.79} & \cellcolor{gsThird}58.82 & \cellcolor{gsSecond}66.91 & 36.03 & 38.97 & 36.76 & 38.24 & 42.65 & 33.82 & \cellcolor{gsSecond}66.91 \\
T3.1 & 10.67 & 12.00 & 9.33 & 16.00 & 18.67 & 18.00 & \cellcolor{gsThird}22.67 & \cellcolor{gsFirst}\textbf{24.67} & \cellcolor{gsSecond}23.33 & 13.33 \\
T4.1 & \cellcolor{gsSecond}54.62 & \cellcolor{gsThird}53.85 & \cellcolor{gsFirst}\textbf{56.92} & 38.46 & 52.31 & 39.23 & 32.31 & 33.08 & 36.15 & \cellcolor{gsThird}53.85 \\
T4.2 & 32.35 & 32.35 & 32.35 & \cellcolor{gsThird}38.24 & \cellcolor{gsSecond}41.18 & 35.29 & \cellcolor{gsThird}38.24 & \cellcolor{gsFirst}\textbf{44.12} & \cellcolor{gsSecond}41.18 & 35.29 \\
T4.3 & \cellcolor{gsThird}72.22 & \cellcolor{gsFirst}\textbf{79.63} & \cellcolor{gsSecond}74.07 & 53.70 & 48.15 & 48.15 & 31.48 & 40.74 & 42.59 & \cellcolor{gsFirst}\textbf{79.63} \\
T4.4 & \cellcolor{gsThird}29.41 & \cellcolor{gsFirst}\textbf{35.29} & \cellcolor{gsSecond}31.76 & \cellcolor{gsSecond}31.76 & \cellcolor{gsThird}29.41 & \cellcolor{gsThird}29.41 & 27.06 & 24.71 & 22.35 & \cellcolor{gsFirst}\textbf{35.29} \\
T4.5 & 22.00 & 20.00 & 17.33 & 24.00 & 21.33 & \cellcolor{gsSecond}29.33 & \cellcolor{gsThird}28.67 & 26.00 & \cellcolor{gsFirst}\textbf{31.33} & 26.00 \\
T5.1 & 79.07 & \cellcolor{gsThird}86.05 & \cellcolor{gsSecond}88.37 & 46.51 & 48.84 & 51.16 & 32.56 & 32.56 & 44.19 & \cellcolor{gsFirst}\textbf{90.70} \\
T5.2 & 19.33 & 20.00 & 18.00 & 23.33 & \cellcolor{gsThird}24.00 & \cellcolor{gsSecond}24.67 & \cellcolor{gsFirst}\textbf{26.67} & 20.67 & 22.00 & 19.33 \\
\midrule
\textbf{Accuracy} & 42.93 & \cellcolor{gsSecond}44.09 & \cellcolor{gsThird}43.89 & 34.80 & 36.99 & 37.15 & 33.26 & 33.76 & 34.75 & \cellcolor{gsFirst}\textbf{46.53} \\
\bottomrule
\end{tabularx}
\end{table*}

\section{Experiments}
\label{sec:experiments}

\label{sec:experimental-setup}
\textbf{Experimental Setup.}
We evaluate GPT-5.6-Terra, Qwen3.5-9B, and Qwen2.5-VL-72B on 1,385 questions across 13 tasks, comparing guidance conditions within each execution model. All conditions allow 12 interaction rounds. We report task-averaged accuracy in Table~\ref{tab:main_results} and analyze paired answers, document reads, and tool execution. For NS/WS/SG, we compute 95\% intervals using 20,000 paired bootstrap resamples within tasks; all nine overall contrast intervals include zero. We also examine 16 question--model cases across all three conditions to trace spatial inspection, constraint checking, and recovery behavior. Appendices~C, E, and~F give the runtime settings, paired statistics, and case records, respectively.

\label{sec:main-results}

\textbf{Finding 1. Skill-body retrieval and task-level outcomes vary across models.}
\label{finding:1}
All WS questions receive the same directory of expert and distractor skills. GPT-5.6-Terra successfully reads a skill body on 91.12\% of questions, compared with 0.14\% for Qwen3.5-9B and 4.91\% for Qwen2.5-VL-72B (Table~\ref{tab:skill-execution-diagnostics}). Despite receiving the same skill directory, the two Qwen models rarely retrieve full procedures, revealing substantial differences in autonomous skill discovery across models.

\begin{table}[t]
\centering
\footnotesize
\captionsetup{skip=3pt}
\caption{\textbf{Skill access and execution.} Body: percentage of WS questions with at least one successful skill-body read. Errors: base-tool error rate. Budget: number of questions reaching the round limit and triggering a forced final answer.}
\label{tab:skill-execution-diagnostics}
\setlength{\tabcolsep}{2.5pt}
\begin{tabular*}{\linewidth}{@{\extracolsep{\fill}}lccc@{}}
\toprule
Model & \makecell{Body\\(\%)} & \makecell{Errors (\%)\\NS $\to$ WS} & \makecell{Budget\\NS $\to$ WS} \\
\midrule
GPT-5.6-Terra & 91.12 & $4.31 \to 9.80$ & $30 \to 18$ \\
Qwen3.5-9B & 0.14 & $30.21 \to 20.97$ & $661 \to 750$ \\
Qwen2.5-VL-72B & 4.91 & $22.35 \to 29.50$ & $102 \to 132$ \\
\bottomrule
\end{tabular*}
\end{table}

\label{sec:task-benefits}
WS and SG have higher task-averaged accuracy than NS for all three models, while their relative ranking varies by model (Table~\ref{tab:main_results}). $\Delta_{\mathrm{expert}}$ is 1.17, 2.19, and 0.51 points for GPT, Qwen3.5-9B, and Qwen2.5-VL-72B, respectively. $\Delta_{\mathrm{gap}}$ is $+0.20$ for GPT, whereas SG leads WS by 0.16 and 0.98 points for the two Qwen models. Task-level changes differ more sharply: on multi-condition filtering, WS changes accuracy relative to NS by +7.41 points for GPT, \ensuremath{-}5.56 for Qwen3.5-9B, and +9.26 for Qwen2.5-VL-72B.

\textbf{Finding 2. Paired executions reveal gaps in spatial scope and temporal correspondence.}
\label{finding:2}
\label{finding:5}
In a boundary-restricted counting case, GPT under WS localizes the marked region and inspects a crop before answering correctly. Its SG plan states the same containment rule, but successive crops lose the intended spatial scope. In a site-selection case, Qwen3.5-9B under WS requests candidate-wise checks of open ground, railway proximity, and residential separation, then answers correctly. These examples locate the procedural demands in the execution itself: preserving the region of interest and applying all criteria to the same candidate.

\begin{figure}[t]
\centering
\includegraphics[width=\linewidth]{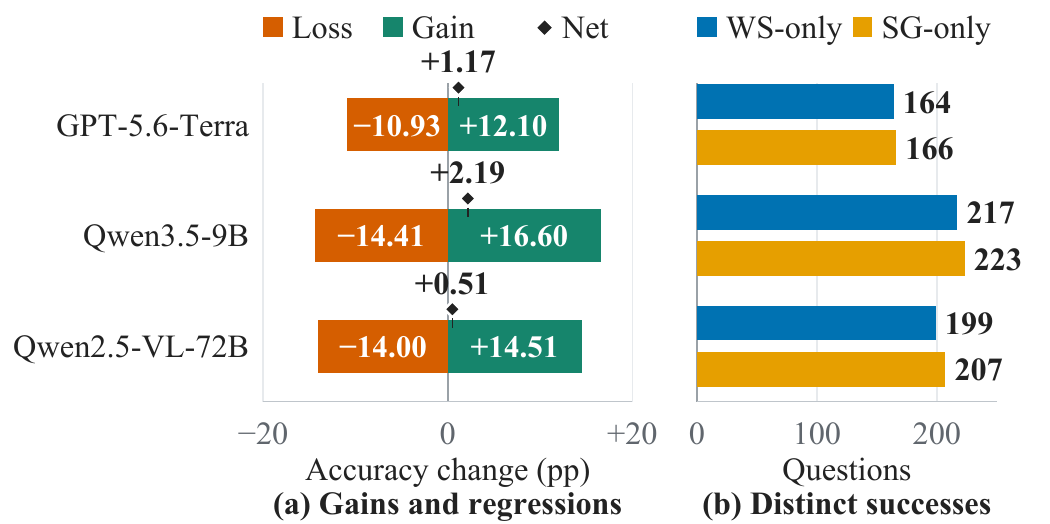}
\captionsetup{skip=3pt}
\caption{\textbf{Paired skill outcomes.} (a) Contributions of NS-to-WS improvements ($G$) and regressions ($L$) to the task-averaged accuracy difference, in percentage points. Diamonds mark net gains. (b) Counts of questions correct under exactly one of WS and SG.}
\label{fig:paired-outcomes}
\end{figure}
In a red-roof counting case, GPT under SG switches from an empty detection result to a description request and answers correctly, while NS and WS exhaust the budget.

Temporal reasoning exposes another execution gap. In a GPT WS change-analysis case, the agent retrieves an assessment skill and repairs a tool-argument error, yet answers incorrectly. In a GPT SG temporal-comparison trajectory, identical normalized crop coordinates map to different source regions across time points. For a Qwen2.5-VL-72B damage-assessment case, the scene-change outputs do not establish the building correspondences and damage labels required by the question. Across the nine configurations formed by the three models and NS/WS/SG, 229 questions remain incorrect. Change detection scores range from 9.33\% to 24.67\%, and damage assessment from 18.00\% to 26.67\%.

Tool invocation and task completion also diverge. Under WS, Qwen3.5-9B has fewer base-tool errors but reaches the round limit on more questions (Table~\ref{tab:skill-execution-diagnostics}). The trajectory cases show why an executable call can leave the task unresolved: its output may concern the wrong spatial region or lack the object correspondence needed to answer.

\label{sec:skill-use-failures}

\textbf{Finding 3. Most gains are offset by regressions on other questions.}
\label{finding:3}
\label{finding:4}
Figure~\ref{fig:paired-outcomes}(a) decomposes the WS--NS difference into improvements and regressions. For GPT, their contributions are 12.10 and 10.93 percentage points, leaving a net gain of 1.17 points. In a quayside selection case, GPT under WS requests all three constraints but follows a visual-tool recommendation that disagrees with the reference answer, whereas NS and SG answer correctly. Another direction case reaches similar object locations under WS and SG, yet WS maps them to a different answer.

WS and SG also solve partly different questions (Figure~\ref{fig:paired-outcomes}(b)): GPT answers 164 correctly only under WS and 166 only under SG. These question-level changes are much larger than the differences between their overall scores.

Failure trajectories suggest candidate procedural revisions, while the observed regressions motivate evaluating those revisions beyond the originating cases. GeoSkillAgent implements this through candidate validation and a separate overall-stability check. It also reevaluates the merged bank to test whether individually useful changes remain useful when combined.

\label{sec:geoskillagent-evaluation}
\begin{samepage}
\textbf{GeoSkillAgent Evaluation.}
We evaluate GeoSkillAgent with GPT-5.6-Terra as the execution model and Claude Opus 4.6 as the patch writer. The static expert library $S_0$ corresponds to GPT-WS in Table~\ref{tab:main_results}, and $S_1$ is the final bank.\par
\end{samepage}

The accepted update adds explicit paired-image arguments, corresponding regional crops, and a fallback to regional object counting to the temporal-comparison procedure. It targets the temporal-correspondence gap in Finding~2: it specifies the \texttt{image1} and \texttt{image2} arguments of \texttt{change\_detect}, whose misnaming caused a failed call in the GPT WS change-analysis case, and crops each changed region from both dates with the same box. Appendix~D.4 details the procedural change.

\begin{table}[t]
\centering
\footnotesize
\captionsetup{skip=3pt}
\caption{\textbf{GeoSkillAgent ablations.} Scores are task-averaged accuracies. Full and static scores follow Table~\ref{tab:main_results}. $\Delta$: difference from Full, in percentage points.}
\label{tab:geoskillagent_refinement}
\setlength{\tabcolsep}{3pt}
\begin{tabular*}{\linewidth}{@{\extracolsep{\fill}}lcc@{}}
\toprule
Method & Accuracy (\%)$\uparrow$ & $\Delta$ \\
\midrule
\textbf{GeoSkillAgent (Full)} & \textbf{46.53} & --- \\
Static expert library $S_0$ (WS) & 44.09 & $-2.44$ \\
w/o Stability Gate & 45.82 & $-0.71$ \\
Random-trace Induction & 44.84 & $-1.69$ \\
Success-trace Induction & 44.46 & $-2.07$ \\
Size-matched Sham Updates & 44.33 & $-2.20$ \\
\bottomrule
\end{tabular*}
\end{table}
In Table~\ref{tab:main_results}, the final-bank evaluation reaches 46.53\% task-averaged accuracy, compared with 44.09\% for static-library WS, a difference of 2.44 percentage points with a paired 95\% interval of $[-0.15,5.03]$. Nine tasks improve, three remain unchanged, and T5.2 declines from 20.00\% to 19.33\%. The largest increase is 8.09 points on density and distribution statistics (T2.3). Matching answers by question ID, 177 change from incorrect to correct and 142 in the reverse direction. Execution also changes: base-tool calls decrease from 2,938 to 2,688, tool errors from 288 to 94, and budget-exhausted questions from 18 to 11.

Table~\ref{tab:geoskillagent_refinement} examines the source of procedural corrections and the checks used to select updates. The failure-based condition scores higher than random- and success-trace induction. Removing the stability gate lowers accuracy by 0.71 points. Size-matched sham updates exceed static-library WS by 0.24 points, compared with 2.44 points for Full. Appendix~E.4 gives the per-task results, matched-answer diagnostics, and ablation definitions.

\section{Conclusion}

\textbf{GeoSkillBench} connects UHR remote-sensing questions, reference skill annotations, procedural documents, and tool trajectories to study autonomous skill discovery and use. The evaluated models differ sharply in whether they retrieve skill bodies. Paired cases reveal persistent gaps in maintaining spatial scope, checking constraints, and establishing temporal correspondence, while paired answers expose regressions beneath positive net differences. These findings motivate agents that preserve spatial context across scales, verify all task constraints for the same candidate, and adapt to tool feedback. \textbf{GeoSkillAgent} extends this evaluation setting to library refinement, using failure feedback to propose procedural revisions and validation and stability checks to screen individual and merged updates.

\clearpage
\section*{LLM Usage Statement}
We used generative AI to assist with manuscript drafting and language editing, research planning, and code development.

We used generative AI models for benchmark data construction and
the agent experiments reported in this work. A vision-language
model generated a subset of questions, answer options, and
candidate answers for GeoSkillBench
(Section~\ref{sec:data-construction-and-statistics}).
Generative models performed agent reasoning and tool use and
supported the skill refinement procedures studied in GeoSkillAgent.
Agent evaluations used GPT-5.6-Terra, Qwen3.5-9B, and Qwen2.5-VL-72B;
Claude Opus 4.6 generated SkillBank patches.

We reviewed all AI-assisted content, including generated
benchmark questions and answers and proposed skill updates, and
a team of 10 experts validated the dataset and the skill library.
The authors take full responsibility for all content of this work.

{
\small
\bibliographystyle{ieeenat_fullname}
\bibliography{skill}
}

\end{document}

%% file: preamble.tex
\usepackage[utf8]{inputenc}
\usepackage[T1]{fontenc}
\usepackage{amsmath,amssymb,amsfonts,bm}
\usepackage{graphicx}
\usepackage{booktabs,multirow,makecell,adjustbox}
\usepackage{array,longtable,tabularx}
\usepackage[dvipsnames]{xcolor}
\usepackage{colortbl}
\usepackage{pifont,fontawesome5}
\usepackage{xspace,microtype,url}

\newcommand{\icohalf}{\textcolor{darkorange}{\ding{51}\kern-0.65em\ding{55}}}
\definecolor{indianred}{rgb}{0.8,0.36,0.36}
\definecolor{bleudefrance}{rgb}{0.19,0.55,0.91}
\definecolor{forestgreen}{rgb}{0.0,0.5,0.0}
\definecolor{ashgrey}{rgb}{0.7,0.75,0.71}
\definecolor{darkorange}{rgb}{1.0,0.55,0.0}
\definecolor{darkorchid}{rgb}{0.6,0.2,0.8}
\definecolor{myforestgreen}{HTML}{2E8B57}
\newcommand{\cmark}{\textcolor{myforestgreen}{\ding{51}}}
\newcommand{\xmark}{\textcolor{red!70}{\ding{55}}}
\definecolor{BurntOrange}{rgb}{0.8,0.33,0.0}

\definecolor{mycolor_green}{HTML}{E6F8E0}
\definecolor{backred}{RGB}{255,190,190}
\definecolor{red}{RGB}{139,0,0}
\definecolor{purple}{HTML}{E6F8E0}
\definecolor{verylightgray}{HTML}{E6F8E0}
\definecolor{rowblue}{rgb}{0.94,0.97,1.0}
\definecolor{lightgray}{gray}{0.95}